\documentclass[10pt,twocolumn]{article}
\usepackage[a4paper,margin=25mm]{geometry}
\usepackage{float}
\usepackage{fontspec,booktabs,xcolor,graphicx,caption,amsmath,array,enumitem}
\usepackage[colorlinks=true,allcolors=blue!50!black]{hyperref}
\setlist{itemsep=1pt,topsep=3pt}
\newfontfamily\jafont{NotoSerifJP-Regular}[
  Path  = fonts/,
  Extension = .ttf
]
\ifdefined\XeTeXlinebreaklocale
  \newcommand{\ja}[1]{{\jafont\XeTeXlinebreaklocale "ja" #1}}
\else
  \newcommand{\ja}[1]{#1}
\fi
\title{Do Situational Severity Tiers for ASR Errors Match Human Judgment?\\ \large A Controlled Single-Error Study of Japanese Business Conversations}
\author{Taishi Yamaoka \quad Jihun Choi\\[2pt] \small Knowledge Work Inc.\\ \small\texttt{taishi.yamaoka@knowledgework.com}}
\date{}
\begin{document}
\maketitle
\begin{abstract}
In systems that record meetings, people who did not attend read a transcript produced by automatic speech recognition (ASR) and act on it. For these readers, errors are not equally serious: a missing filler rarely does harm, while a flipped negation tells them the opposite of what was said. Error rates, the most widely used measure, nevertheless count every error equally. We examine whether automatic ways of measuring the severity of errors agree with the judgment of Japanese readers. We prepared 112 transcripts of business utterances, each with a single error, and asked people to assign each error to one of three tiers and to rate it from 0 to 10. The tiers assigned by large language models (LLMs) match the human majority for 79\% of the 80 items tested, and for almost all items in the highest tier. Human scores rise with the tier, but inside the highest tier negation is rated above dates, proper nouns and conditions. Character error rate (CER) and BERTScore do not follow the human scores, and sentence-embedding distance follows them only weakly, although reversals of meaning share a direction in embedding space. LLM scores correlate with the human scores at 0.92 and reproduce the human ordering well. Their level differs from that of humans, but about twenty human-rated items were enough to correct it in our data.
\end{abstract}

\section{Introduction}


Automatic speech recognition (ASR) plays a central role in systems that record meetings. If only the audio is stored, people must listen to it again whenever they want to check what was said; with a transcript, they can search the meeting and read it back. One important use of such systems is to convey a meeting to people who were not there. After a sales meeting, for example, a colleague who did not attend reads the transcript and carries on with the work. This reader has not heard the conversation, so an error in the transcript may go unnoticed and lead to action based on incorrect information. A transcript should therefore avoid errors in the places that affect what the reader understands and does.

Not every error, however, affects what the reader understands or does. A missing filler usually causes no trouble at work, but if ``we will order'' is transcribed as ``we will not order'', the reader is told the opposite. Errors thus differ in how serious they are. In Japanese, serious differences of this kind arise from very small changes in the text. Negation is marked at the end of the sentence, so changing \ja{ます} (\mbox{\emph{-masu}}) to \ja{ません} (\mbox{\emph{-masen}}) is enough to reverse the meaning of the predicate. Case particles of a single character show who does what to whom. Many words also share a reading, and when a recognizer picks the wrong homophone, the sentence sounds the same but means something else.

Word error rate (WER) and character error rate (CER), which are widely used to evaluate ASR, do not reflect these differences, because they count an error in any word or character as one error. In CER, dropping a filler and changing \ja{ます} to \ja{ません} are both errors of one or two characters. To evaluate transcripts from the reader's point of view, we need to measure how serious the errors are as well as how many there are.

There are several candidates for measuring severity automatically. One is to divide errors into tiers according to their consequences for the reader. SITAR~\cite{sitar} has large language models (LLMs) assign errors to three such tiers. Others are metrics that use embeddings to measure how close two sentences are in meaning~\cite{bertscore,semdist}, and methods that ask an LLM to score the transcript~\cite{laser,ellis}. Before any of these is used to evaluate Japanese transcripts, we need to know whether it agrees with the severity that readers perceive.

In this paper, we study how serious people find errors in transcripts of Japanese business conversations and compare their judgments with these methods. We describe severity in two ways: a \emph{tier} is one of the three categories of SITAR, and a \emph{score} is a value from 0 to 10. In our setup, each transcript contains exactly one error, which removes the effect of the number of errors and lets us compare error types. We answer four research questions (RQs):
\begin{itemize}[leftmargin=1em,itemsep=3pt]
\item \textbf{RQ1 (Section~\ref{sec:rq1}): Do humans and LLMs assign the same tier to the same error?}\\ We first compare humans and LLMs at the coarse level of the three SITAR tiers. We ask people to choose a tier for each error and compare their choices with the tiers assigned by LLMs. The two agree for about 80\% of the items, and where they differ, humans mostly choose the more severe tier.
\item \textbf{RQ2 (Section~\ref{sec:rq2}): What do finer human scores show that the tiers do not?}\\ We then measure the severity of the same errors at a finer level. A second group of people gives each error a score from 0 to 10, and we examine how the scores differ between tiers and between error types inside a tier. Scores rise with the tier, but error types still differ inside the highest tier.
\item \textbf{RQ3 (Section~\ref{sec:rq3}): Do existing automatic evaluation metrics capture the differences in human scores that the tiers leave unexplained?}\\ We compare the human scores with CER, which compares surface forms, and with BERTScore and sentence-embedding distance, which compare meaning. None of them captures much of the variation inside the highest tier, although reversals of meaning share a direction in embedding space.
\item \textbf{RQ4 (Section~\ref{sec:rq4}): Can LLM scores stand in for human scores?}\\ We have LLMs score the errors on the same 0--10 scale and examine the ordering and the level separately. The ordering agrees well with that of humans, and in our data a small number of items scored by humans was enough to correct the level.
\end{itemize}
Our contribution is a set of human tiers and human scores by error type for transcripts of Japanese business conversations, and a comparison of tiers, existing automatic evaluation metrics and LLM scores with human judgment on the same items.

Section~\ref{sec:related} reviews related work, and Section~\ref{sec:setup} describes the experimental setup shared by the four questions. The next four sections give the method, results and discussion for each RQ in turn. Section~\ref{sec:disc} summarizes the results, discusses them as a whole and concludes with directions for future work.

\section{Related Work}
\label{sec:related}
\paragraph{Alternatives to error rate.} Error rate correlates only moderately or weakly with how people judge and use transcripts~\cite{mishra,kafle17,favre}. Proposed alternatives include weighting errors by their predicted impact~\cite{mishra,kafle17}, embedding-based metrics such as BERTScore~\cite{bertscore} and semantic distance~\cite{semdist,kim22}, and judgments by LLMs~\cite{laser,ellis}. For Japanese, there are a CER that does not penalize spelling variants~\cite{karita} and a benchmark that weights errors by layer~\cite{jdb}.

\paragraph{Comparing metrics with human judgment.} Which metric comes closest to human judgment depends on the language and the data. On HATS~\cite{hats}, a French data set, BERTScore agrees with human choices more often than CER does, and the best LLMs agree more often than either error rates or embedding-based metrics~\cite{llmeval}. On HATS-en~\cite{hatsen}, an English data set, embedding-based metrics do not clearly outperform CER. In medical dialogue, sentence-embedding distance~\cite{whetten} and LLM judgments~\cite{ellis} agree with human severity labels better than WER does. For Japanese, Itoh et al.~\cite{itoh} had five people rate ASR output of business e-mail text on a 0--5 scale and predicted the ratings from features such as error proportions and errors in keywords.

\paragraph{Severity of errors.} The severity of individual errors has been studied in terms of the gravity of error regions in broadcast speech~\cite{luzzati}, how easily a word can be recovered from its context~\cite{tholly}, and the effect on caption viewers~\cite{ner,apone}. In real ASR output, however, sentences differ in the number of errors, so human ratings reflect the quantity of errors as well as their type~\cite{itoh}. The effect of type can be isolated by limiting each sentence to one type of error~\cite{kafle16} or to a single edit. Single edits have been used to study the behavior of LLM agents~\cite{speechevalx}, readers' ratings of errors in optical character recognition~\cite{ocr}, and metrics for machine translation~\cite{demetr}.

\paragraph{SITAR.} SITAR~\cite{sitar} evaluates a transcript by how far each error distorts the situation. It has three tiers; in T0 the situation is preserved; in T1 the reader's perception changes but the intended outcome is preserved; in T2 the outcome changes. The nominal severity of T0 is zero, and errors in the same tier carry the same weight. There are also intermediate positions in steps of one third, which makes seven positions in all. The severity of a sentence is that of its most severe error plus a bounded refinement from the others. The tier labels used for training are produced by LLMs. The human check was done in English: two annotators assigned tiers to 120 errors, with an agreement of $\kappa=0.84$.

\section{Experimental Setup}
\label{sec:setup}
This section describes the questionnaires, the raters, and the tiers and scores, which are shared by the four questions.

\subsection{Questionnaire Setup}
Comparing the severity of error types requires that everything other than the type be held constant. We therefore introduced errors of different types, one at a time, into the same base utterances. We first prepared 16 base utterances of the kind spoken in sales meetings. They are 32--48 characters long, 39.5 on average. Each contains a filler or a self-repair, and most contain a name, a date and an amount. From each base utterance we then made seven transcripts, each differing from it in exactly one place and each with a different type of error. This gives 112 items. The errors fall into the 12 types in Table~\ref{tab:types}. The base utterances and the errors were drafted with Claude, then checked and revised by the authors. Because each item has only one error, CER with punctuation removed is small: the median is 4.6\%, and the range is 2.3--23.3\%.

We divided the 112 items into seven questionnaire forms of 16 items. Each form contains one transcript made from each of the 16 base utterances. A rater answers only one form and so never sees the same base utterance twice.

\begin{table*}[t]
\centering\footnotesize\setlength{\tabcolsep}{4pt}
\caption{Error types with examples (correct text $\rightarrow$ transcript). Phon.: edit distance between the two pronunciations in the example, counted in phonemes, with a long vowel counted as two vowels. $n$: number of items. Human and LLM: mean score of the type. CER: mean of the type. Section~\ref{sec:llmscore} describes how the LLM scores were obtained.}
\label{tab:types}
\begin{tabular}{@{}l>{\raggedright\arraybackslash}p{7.1cm}lrrrrr@{}}
\toprule
Error type & Example & Changed sounds & Phon. & $n$ & Human & LLM & CER (\%)\\
\midrule
Negation & \ja{発注します → 発注しません} (will order $\rightarrow$ will not order) & \emph{shimasu} $\rightarrow$ \emph{shimasen} & 2 & 11 & 8.0 & 8.6 & 5.3\\
Amount / quantity & \ja{5年契約 → 4年契約} (five-year $\rightarrow$ four-year contract) & \emph{gonen} $\rightarrow$ \emph{yonen} & 1 & 10 & 7.5 & 7.7 & 2.8\\
Date / time & \ja{4日までに → 8日までに} (by the 4th $\rightarrow$ by the 8th) & \emph{yokka} $\rightarrow$ \emph{yooka} & 1 & 11 & 7.2 & 7.0 & 2.8\\
Deletion & \ja{1割引きで → 割引きで} (10\% discount $\rightarrow$ discount) & \emph{ichi} $\rightarrow$ (none) & 3 & 7 & 6.7 & 6.2 & 9.4\\
Proper noun & \ja{加藤 → 佐藤} (Kato $\rightarrow$ Sato) & \emph{katoo} $\rightarrow$ \emph{satoo} & 1 & 11 & 6.7 & 6.6 & 2.8\\
Condition / scope & \ja{ご契約なら → ご契約から} (if you sign $\rightarrow$ from signing) & \emph{nara} $\rightarrow$ \emph{kara} & 1 & 11 & 6.0 & 5.4 & 5.5\\
Insertion & \ja{無料で → ほぼ無料で} (free $\rightarrow$ almost free) & (none) $\rightarrow$ \emph{hobo} & 4 & 7 & 6.0 & 5.0 & 5.8\\
Particle & \ja{SSOを → SSOも} (SSO, object $\rightarrow$ SSO, too) & \emph{o} $\rightarrow$ \emph{mo} & 1 & 10 & 5.2 & 3.5 & 3.8\\
Homophone & \ja{20ID → 二重ID} (20 IDs $\rightarrow$ duplicate ID) & \emph{nijuu} $\rightarrow$ \emph{nijuu} & 0 & 8 & 4.7 & 2.9 & 3.8\\
Nonsense word & \ja{納品に → のうびんに} (delivery $\rightarrow$ a non-word) & \emph{noohin} $\rightarrow$ \emph{noobin} & 1 & 9 & 4.4 & 2.5 & 11.5\\
Filler & \ja{木村から → 木村から、えー、} (filler inserted) & (none) $\rightarrow$ \emph{ee} & 2 & 8 & 2.7 & 0.0 & 5.9\\
Function-word variant & \ja{使っています → 使ってます} (contracted form) & \emph{teimasu} $\rightarrow$ \emph{temasu} & 1 & 9 & 2.6 & 0.3 & 4.3\\
\bottomrule
\end{tabular}
\end{table*}

\subsection{Raters}
\label{sec:raters}
The study had two steps, a screening survey followed by the main surveys. We recruited raters through Freeasy,\footnote{\url{https://freeasy-survey.com/}} a Japanese online survey panel. The screening survey had five questions
and was answered by 2,000 panel members aged 20--64, 200 for each combination of sex and ten-year age band. All were company employees, executives or civil servants, and worked in manufacturing, information and communications, construction, finance and insurance, or real estate. The survey asked for their current job type, the total time they had worked in sales, how often they meet customers or business partners, how often they read automatic transcripts, and how satisfied they are with the accuracy of those transcripts. From the answers on sales experience, we formed two groups. Group A consists of 873 people with at least one year of sales experience in total, and group B is 1,051 people without. The 76 people with less than one year of experience belong to neither group and are not used in the main surveys or in any analysis.

We then ran two main surveys with raters from these two groups. The tier survey in Section~\ref{sec:rq1} asked for a tier, and the score survey in Section~\ref{sec:rq2} asked for a score. Every form was fielded to group A and group B separately, and no one answered both surveys.

\subsection{Tiers and Scores}
\label{sec:tierdef}
We measure severity as a tier and as a score. The tiers are the three categories T0, T1 and T2 as defined in SITAR~\cite{sitar}; Appendix~\ref{app:inst} gives the definitions we used. We do not use intermediate positions. As in SITAR, LLMs assigned the tier of each item. We used four models: Claude Haiku 5.5, Sonnet 5.5, Opus 5.5 and Fable 5.2.\footnote{\url{https://platform.claude.com/docs/en/models/overview}} By majority vote, 22 items are T0, 31 are T1 and 59 are T2; Appendix~\ref{app:tiers} breaks these down by error type. Below, we call the tier decided by the majority of the LLMs the \emph{LLM tier} and the tier decided by the majority of the human raters the \emph{human tier}.

A score is a value from 0 to 10, where a higher value means a more severe error. The \emph{human score} of an item is the mean of the scores given by the human raters, and the \emph{LLM score} is the mean of the scores given by the LLMs. Sections~\ref{sec:ratings} and \ref{sec:llmscore} describe how the scores were collected.

\section{RQ1: Agreement Between Human and LLM Tiers}
\label{sec:rq1}
We test whether the LLM tiers agree with the human tiers by asking people for a tier directly.

\subsection{Collecting the human tiers}
\label{sec:tiersurvey}
Each rater was presented with the correct text and the transcript and instructed to choose one of three options that paraphrase SITAR's three tiers in plain Japanese for the raters: (a) the content is unchanged; (b) it is distracting but the result does not change; (c) the result changes.
The survey covered 80 of the 112 items, with one attention check in each form. We used 159 responses.
Of these respondents, we excluded those who failed the attention check or gave the same answer to 15 or more of the 16 items. This left 112 raters, 52 in group A and 60 in group B. Each item received 17--26 valid judgments, with the median of 24. The human tier of an item is the option chosen most often; four ties were resolved by the mean choice.

\subsection{Agreement with the LLM tiers}
\label{sec:direct}
The comparison between two tier sets (Table~\ref{tab:direct}) shows that humans and LLMs
agree on about 80\% of the items. They match for 63 of the 80 items, or 79\%, presenting Cohen's $\kappa$ of 0.63. Especially in T2, they match for 43 of 45 items. All 17 disagreements are those off by one tier, and in 15 out of the 17 off-by-one disagreements the human tiers are more severe. This result suggests that humans tend to choose one tier higher than LLMs, and individual judgments show the same tendency: for T0 items, 44\% of the judgments are (a) and 44\% are (b). Since options (a), (b) and (c) correspond to T0, T1 and T2, these 44\% and the 12\% for (c) mean that more than half of the judgments place the T0 items in a higher tier than the LLMs did. For T1 items, likewise, 40\% of the judgments are (c), one tier higher, while only 14\% are (a), one tier lower.

The agreement among the raters is moderate; for the median item, 64\% of the raters chose the most frequent option. The split-half reliability of the mean choice is 0.89.

\begin{table}[t]
\centering\small\setlength{\tabcolsep}{3.5pt}
\caption{Human tiers and individual judgments by LLM tier (80 items). (a)--(c) are the options in Section~\ref{sec:tiersurvey}.}
\label{tab:direct}
\begin{tabular}{@{}lrrrrrrr@{}}
\toprule
 & & \multicolumn{3}{c}{Human tier} & \multicolumn{3}{c}{Judgments}\\
\cmidrule(lr){3-5}\cmidrule(l){6-8}
LLM tier & Items & T0 & T1 & T2 & (a) & (b) & (c)\\
\midrule
T0 & 16 & \textbf{7} & 9 & 0 & 44\% & 44\% & 12\%\\
T1 & 19 & 0 & \textbf{13} & 6 & 14\% & 46\% & 40\%\\
T2 & 45 & 0 & 2 & \textbf{43} & 9\% & 23\% & 69\%\\
\bottomrule
\end{tabular}
\end{table}

\subsection{Discussion}
In our data, the three tiers can serve as a first partition for Japanese as well. Humans and LLMs agree best on errors that change the outcome, and this is likely to be the boundary that matters most to a reader who acts on the transcript. Where they disagree, humans choose the more severe tier for almost all items.

At the boundary between T0 and T1, judgments of the T0 items are split almost evenly between ``the content is unchanged'' and ``it is distracting but the result does not change''. A filler or a spelling variant can fit both descriptions at once. This boundary may therefore depend on how much a reader is bothered by the text as well as on its content. At the boundary between T1 and T2, humans place 6 of the 19 items with LLM tier T1 in T2. A metric based on LLM tiers would count these items as preserving the outcome, although the most frequent human judgment is that they change it.

\section{RQ2: Tiers and Severity Scores}
\label{sec:rq2}
Even when the tiers agree, there may be differences in severity inside a tier. We therefore asked for severity on a finer scale, from 0 to 10, and examined how much of the variation the tiers explain. This section focuses on how the human scores relate to the tiers; Section~\ref{sec:rq4} compares them with LLM scores.

\subsection{Collecting the human scores}
\label{sec:ratings}
The score survey used all seven forms and so covers all 112 items. Raters saw the correct text and the transcript side by side, with the differing part highlighted, and answered: ``How much is this error likely to affect work?'' On the scale, 0 indicates ``no effect'' and 10 ``leads directly to serious trouble or to a wrong decision or action''. They were told to imagine that they had not attended the meeting and had to act on the transcript alone. As in the tier survey, each form had one attention check. The five forms also used in the tier survey carried a verbal label at the midpoint of the scale, and the other two did not; Appendix~\ref{app:raters} compares them.

Of 211 respondents, we excluded those who failed the attention check or gave the same score to 15 or more of the 16 items. This left 145 raters, 70 in group A and 75 in group B, and 14--24 valid scores per item.

Individual raters agree only moderately, with a single-rater intraclass correlation of 0.33. The item means are nevertheless reliable, with a split-half reliability of 0.91. The ordering of items is also stable across groups of raters: the item means correlate at 0.86 between raters with and without sales experience and at 0.83 between men and women. Appendix~\ref{app:raters} gives the details.

We estimate the differences between tiers and between error types with a linear mixed model of the individual scores, with random effects for raters and items. Because each error type has only 7--11 items, differences between adjacent types are estimated imprecisely. We interpret only differences whose confidence interval (CI) excludes zero.

\subsection{Scores by tier}
\label{sec:tiers}
\begin{table}[t]
\centering\small
\caption{Mean severity by LLM tier (112 items). SD: standard deviation of the human item means.}
\label{tab:tier}
\begin{tabular}{@{}lrrrrr@{}}
\toprule
Tier & Items & Human mean & SD & Claude & Gemini\\
\midrule
T0 & 22 & 3.0 & 0.9 & 0.5 & 0.3\\
T1 & 31 & 5.1 & 1.2 & 3.3 & 3.5\\
T2 & 59 & 7.1 & 0.9 & 7.2 & 8.7\\
\bottomrule
\end{tabular}
\end{table}

Human scores rise with the tier. As Table~\ref{tab:tier} shows, the human means for the three LLM tiers are 3.0, 5.1 and 7.1. The Spearman correlation between tier and item mean is 0.81. In the mixed model, T1 is 2.0 points above T0 (95\% CI 1.5--2.5) and T2 is 4.1 points above T0 (3.6--4.5). Of the 145 raters, 126 rate their T2 items above their T0 items.

The tier that is nominally worth zero, however, is not rated zero. Fillers and function-word variants were written so as not to change the content, yet humans give them 2.6--2.7 points, where the LLMs give 0.0--0.3. Tiers explain 73\% of the variance of the item means, and error types explain 81\%.

\subsection{Error types inside a tier}
\label{sec:types}
\begin{figure}[t]
\centering
\includegraphics[width=\linewidth]{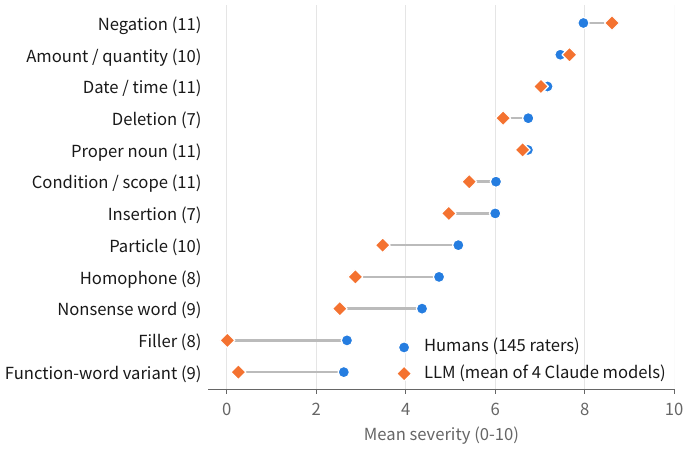}
\caption{Mean severity by error type, rated by humans and by LLMs. LLM values are means of four models. Numbers in parentheses are item counts.}
\label{fig:cat}
\end{figure}

We next ask whether errors in the same tier are rated as equally serious. Figure~\ref{fig:cat} shows the mean score of each error type. Among the types that fall wholly or mostly in T2, negation is rated above conditions by 1.9 points (95\% CI 1.3--2.6), above proper nouns by 1.3 points (0.6--2.0) and above dates by 0.8 points (0.1--1.5). Negation is 0.5 points above amounts, but the interval, $-0.2$ to 1.2, includes zero. The other differences between adjacent types cannot be established with the present number of items either. The three nominal tiers do not distinguish error types inside T2, but the scores differ between some of them.

Particles appear to be difficult to handle with tiers. Of the 10 particle items, the LLM tier is T0 for three, T1 for five and T2 for two, and the human means also range from 4.0 to 7.1. Whether a particle error matters seems to depend on whether it changes who does what. When \ja{木村から} (from Kimura) is transcribed as \ja{木村に} (to Kimura), the direction of a delivery is reversed, and the item is rated 7.1.

\begin{table}[t]
\centering\small
\caption{Error types inside T2: mean score (112 items) and share of ``the result changes'' in the tier survey (80 items).}
\label{tab:t2}
\begin{tabular}{@{}lrrr@{}}
\toprule
Error type & T2 items & Mean score & ``Result changes''\\
\midrule
Negation & 11 & 8.0 & 77\%\\
Amount / quantity & 10 & 7.5 & 81\%\\
Date / time & 11 & 7.2 & 70\%\\
Proper noun & 11 & 6.7 & 57\%\\
Condition / scope & 6 & 6.6 & 59\%\\
\bottomrule
\end{tabular}
\end{table}

\subsection{Results with the human tiers}
\label{sec:htiers}
\begin{table}[t]
\centering\small
\caption{Mean human score by LLM tier and by human tier (80 items).}
\label{tab:htier}
\begin{tabular}{@{}lrrrr@{}}
\toprule
 & \multicolumn{2}{c}{LLM tier} & \multicolumn{2}{c}{Human tier}\\
\cmidrule(lr){2-3}\cmidrule(l){4-5}
Tier & Items & Mean & Items & Mean\\
\midrule
T0 & 16 & 2.8 & 7 & 2.3\\
T1 & 19 & 5.3 & 24 & 4.3\\
T2 & 45 & 7.1 & 49 & 7.0\\
\midrule
Variance explained & \multicolumn{2}{r}{73\%} & \multicolumn{2}{r}{73\%}\\
Overlap of T1 and T2 & \multicolumn{2}{r}{71\%} & \multicolumn{2}{r}{60\%}\\
T1 item above T2 item & \multicolumn{2}{r}{15\%} & \multicolumn{2}{r}{4\%}\\
\bottomrule
\end{tabular}
\end{table}

The results so far are based on the LLM tiers. Table~\ref{tab:htier} gives the results with the human tiers of Section~\ref{sec:direct}. Mean scores again rise with the tier, and the tiers explain about as much of the variance. The difference lies between T1 and T2, which the human tiers separate better. The overlap between the distributions of individual scores of T1 and T2 items falls from 71\% with the LLM tiers to 60\% with the human tiers. The difference is $-11$ points (95\% CI $-22$ to $-2$); Appendix~\ref{app:tiers} describes how it is computed. The share of pairs in which a T1 item has a higher mean than a T2 item also falls, from 15\% to 4\%.

Similar differences inside T2 are seen with the human tiers. Within the 49 items that humans place in T2, negation averages 8.1, amounts 7.3 and dates 7.1, all above proper nouns at 6.6. The answers to the tier survey show a similar pattern. As Table~\ref{tab:t2} shows, ``the result changes'' is chosen most often for amounts and negation, then for dates, and least often for conditions and proper nouns. The mean choice of an item correlates with its human score at $r=0.86$.

\subsection{Discussion}
Negation, amounts, dates and proper nouns mostly fall in the highest tier, but negation is rated above dates and proper nouns. One possible reason is whether readers can notice the error and make up for it. A sentence with a flipped negation often reads naturally and gives little hint that anything is wrong, whereas someone who knows the customer may notice a wrong name. Our raters saw the correct text, however, so testing this explanation requires a survey of readers who see only the transcript.

Giving each error type its own weight could capture part of the variation that three tiers miss, since error types explain 81\% of the variance of the item means and tiers explain 73\%. Estimating such weights would need more items per type than we have. SITAR's intermediate positions may also be able to express these differences, but we did not test them.

A single weight may not suit particle errors. The same one-character change can be harmless, or it can reverse who does what to whom. This is probably why the LLMs spread the particle items over all three tiers. It may be better to divide particle errors by their effect on the roles in the sentence.

That T0 is not rated zero does not by itself mean that a metric should give T0 some weight. Raters were shown where the error was before being asked about it, which may have raised the scores of harmless differences.

\section{RQ3: Existing Automatic Evaluation Metrics and Human Scores}
\label{sec:rq3}
We now ask whether existing automatic evaluation metrics capture the differences that the tiers leave unexplained in RQ2. We compare the human scores with two types of metrics: those that compare the surface forms of the correct text and the transcript, and those that compare their meaning using dense embedding vectors.

\subsection{Metrics and comparison}
\label{sec:metricsetup}
The surface-based metric is CER, computed with punctuation removed. The semantic metrics are of two kinds, BERTScore~\cite{bertscore} and the cosine distance between sentence embeddings~\cite{semdist}. For BERTScore we use two encoders, bert-base-multilingual-cased\footnote{\url{https://huggingface.co/google-bert/bert-base-multilingual-cased}} and cl-tohoku/\allowbreak bert-base-japanese-v3~\cite{devlin,tohokubert}, and convert the score to a distance as $1-F_1$. For sentence embeddings we use four encoders: multilingual-e5-large,\footnote{\url{https://huggingface.co/intfloat/multilingual-e5-large}} GLuCoSE-base-ja-v2, ruri-large\footnote{\url{https://huggingface.co/cl-nagoya/ruri-large}} and LaBSE\footnote{\url{https://huggingface.co/sentence-transformers/LaBSE}}~\cite{glucose,e5,ruri,labse}. Appendix~\ref{app:emb} gives the settings.

For each metric we report the Pearson and Spearman correlation with the human score over the 112 items. Because the base utterances differ in length and content, we also report \emph{pair accuracy}. It is computed over the 235 pairs of transcripts of the same base utterance whose human scores differ by at least one point, and is the share of these pairs that the metric orders as humans do. Intervals for correlations are 95\% bootstrap intervals over items.

\subsection{Surface-based metric: CER}
\begin{figure}[t]
\centering
\includegraphics[width=\linewidth]{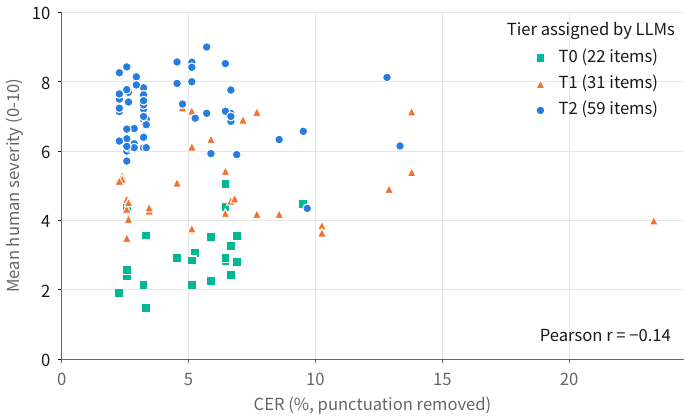}
\caption{CER and human score (112 items). Marker shape shows the LLM tier.}
\label{fig:cer}
\end{figure}

\begin{table*}[t]
\centering\small
\caption{Agreement of existing automatic evaluation metrics with the human score (112 items). $r_{\mathrm{T2}}$: Pearson $r$ within T2. $r_{\mathrm{edit}}$: Pearson $r$ with the number of changed characters.}
\label{tab:metrics}
\begin{tabular}{@{}lrrrrr@{}}
\toprule
Metric & Pearson $r$ & Spearman $\rho$ & $r_{\mathrm{T2}}$ & Pair accuracy & $r_{\mathrm{edit}}$\\
\midrule
CER & $-0.14$ & $-0.19$ & $-0.11$ & 45\% & $0.90$\\
\midrule
BERTScore distance (multilingual BERT) & $-0.27$ & $-0.28$ & $0.18$ & 34\% & $0.83$\\
BERTScore distance (Tohoku BERT v3) & $-0.33$ & $-0.35$ & $-0.14$ & 33\% & $0.74$\\
\midrule
Sentence-embedding distance (multilingual-e5-large) & $0.35$ & $0.40$ & $0.27$ & 66\% & $0.19$\\
Sentence-embedding distance (GLuCoSE-base-ja-v2) & $0.16$ & $0.33$ & $-0.12$ & 66\% & $0.19$\\
Sentence-embedding distance (ruri-large) & $0.44$ & $0.51$ & $0.05$ & 77\% & $-0.08$\\
Sentence-embedding distance (LaBSE) & $0.26$ & $0.29$ & $0.17$ & 63\% & $0.30$\\
\midrule
Human score & & & & & $-0.26$\\
\bottomrule
\end{tabular}
\end{table*}

In our data, CER shows little relation to severity. Figure~\ref{fig:cer} plots CER against the human score, and Table~\ref{tab:metrics} gives the results for all metrics. CER correlates with the human score at $-0.14$ (95\% CI $-0.29$ to $0.01$) and orders 45\% of the pairs from the same base utterance as humans do.

Because the number of errors is fixed here, what remains in CER is the length of the single error. The number of changed characters correlates with CER at 0.90 and with the human scores at $-0.26$. The 14 items in which four or more characters change are nonsense words, fillers and deletions. In our data, the effect of the number of changed characters therefore cannot be separated from that of the error type.

\subsection{Semantic metrics: BERTScore and sentence embeddings}
\begin{table}[t]
\centering\small\setlength{\tabcolsep}{4pt}
\caption{Rank of each error type by its mean value. Rank 1 is the most severe, and ranks are based on unrounded means. BS: BERTScore distance with Tohoku BERT v3. Bold: three or more ranks away from the human rank.}
\label{tab:rank}
\begin{tabular}{@{}lrrrrr@{}}
\toprule
Error type & Human & CER & BS & ruri & e5\\
\midrule
Negation & 1 & \textbf{6} & \textbf{5} & \textbf{4} & \textbf{6}\\
Amount / quantity & 2 & \textbf{12} & \textbf{10} & 3 & 4\\
Date / time & 3 & \textbf{10.5} & \textbf{11} & \textbf{7} & \textbf{7}\\
Deletion & 4 & 2 & 3 & 5 & 5\\
Proper noun & 5 & \textbf{10.5} & \textbf{12} & \textbf{1} & 3\\
Condition / scope & 6 & 5 & 6 & 8 & \textbf{9}\\
Insertion & 7 & \textbf{4} & 7 & 9 & \textbf{10}\\
Particle & 8 & 8 & 8 & \textbf{11} & \textbf{11}\\
Homophone & 9 & 9 & \textbf{4} & \textbf{2} & \textbf{2}\\
Nonsense word & 10 & \textbf{1} & \textbf{1} & \textbf{6} & \textbf{1}\\
Filler & 11 & \textbf{3} & \textbf{2} & 10 & \textbf{8}\\
Function-word variant & 12 & \textbf{7} & \textbf{9} & 12 & 12\\
\bottomrule
\end{tabular}
\end{table}

Semantic metrics compare meaning rather than characters, so one would expect them to be closer to human scores than CER. BERTScore distance, however, correlates negatively with the human scores for both encoders, at $-0.27$ and $-0.33$. It orders 33--34\% of the pairs as humans do, fewer than CER. Its correlation with the number of changed characters is 0.83 and 0.74, so like CER it appears to follow mainly the number of characters. As Table~\ref{tab:rank} shows, both CER and BERTScore place nonsense words and fillers among the severe types and amounts, dates and proper nouns among the mild ones.

\begin{figure}[t]
\centering
\includegraphics[width=\linewidth]{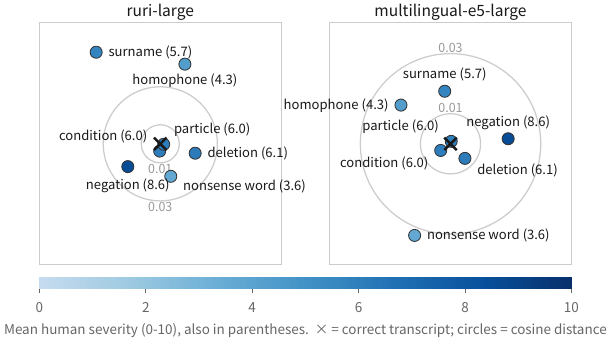}
\caption{Cosine distance of seven erroneous transcripts of one utterance from the correct text ($\times$), displayed in two dimensions by metric MDS. Numbers in parentheses are human scores. Among the utterances with a negation item, we show the one with the lowest rank correlation between distance and human score.}
\label{fig:emb}
\end{figure}

Sentence-embedding distance, in contrast, correlates positively with the human scores for all four encoders. The correlations are 0.16--0.44, and 63--77\% of the pairs are ordered as humans order them. Fillers and function-word variants lie close to the correct text, in line with the human scores. The distance gives little information about the order of the harmful errors, however: within T2 the correlations are only $-0.12$ to 0.27. The encoders seem to respond mainly to whether a word has been replaced. Homophones, which humans rank ninth, are ranked second by both ruri-large and multilingual-e5-large, while particle errors are as close to the correct text as fillers. Negation is ranked fourth and sixth. Figure~\ref{fig:emb} shows an example from one utterance. Embedding-based metrics for text generation have also been reported to be insensitive to negation~\cite{anschutz} and to changed numbers~\cite{demetr}. Appendix~\ref{app:emb} lists the most distant items.

\subsection{Analysis of the embeddings}
The embeddings themselves may contain differences that the distance does not show. We therefore ask whether they hold more information than the distance. For each item, we L2-normalize the embeddings of the erroneous and the correct text and take their difference, which we call the \emph{difference vector}. We predict the human score by ridge regression from (i) the distance, (ii) the difference vector, (iii) both, and (iv) a one-hot code of the error type. The difference vector is reduced to 20 dimensions by a principal component analysis fitted on the training folds. We evaluate by cross-validation that holds out all items of one base utterance at a time, and choose the regularization strength inside the training folds. We repeat the analysis with 10 and 40 components and interpret only results that do not depend on this choice.

\begin{figure*}[t]
\centering
\includegraphics[width=\linewidth]{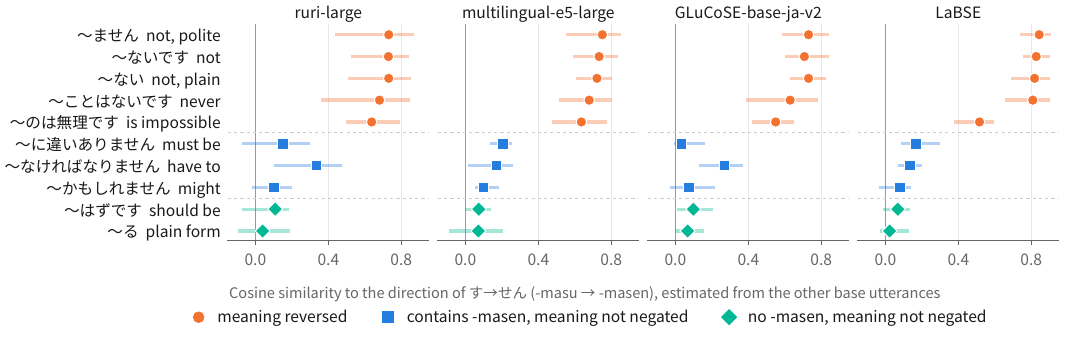}
\caption{Cosine similarity between the difference vectors of ten rewrites of the end of the sentence and the direction of \ja{す}$\rightarrow$\ja{せん} (\emph{-masu} $\rightarrow$ \emph{-masen}). Markers are means and bars are ranges over 14 utterances. The direction is estimated from the other 13 utterances.}
\label{fig:neg}
\end{figure*}

\paragraph{Regression on the difference vector.} The error type alone predicts the human scores of held-out items with $r=0.87$. Adding the difference vector to the type hardly changes the correlation for any of the four encoders. Without the type, the correlation is 0.08--0.39 for the distance alone and 0.39--0.50 for the distance with the difference vector. Once the mean of each error type is removed from the predictions and the human scores, however, the remaining correlation is at most 0.22. This suggests that what the direction adds is mainly information about the error type. Appendix~\ref{app:emb} gives the details.

\paragraph{The direction of negation.} The encoders do respond to negation. Among the 112 items, the difference vectors of the negation items are more alike than those of any other type. Nine of the 11 negation items, however, are the same edit, \ja{す}$\rightarrow$\ja{せん}, so the similarity could come from the characters. To separate the two, we rewrote the end of 14 base utterances in ten ways and compared each rewrite with the \ja{す}$\rightarrow$\ja{せん} direction. Figure~\ref{fig:neg} shows the results.

Expressions that reverse the meaning align with this direction whether or not they contain \ja{せん}. The similarity is 0.52--0.84 across all five of them, which include \ja{ません}, \ja{ないです} (``not'') and \ja{のは無理です} (``is impossible''). In contrast, expressions that contain \ja{ません} but do not reverse the meaning, such as \ja{に違いありません} (``must be''), reach only 0.03--0.34, and the other non-reversing expressions 0.02--0.11. Because \emph{different} expressions of a reversal share the direction, it seems to correspond to the reversal of meaning more than to the characters.

The distance also responds to negation, but only weakly. With ruri-large, sentences rewritten as negations lie closer to the original than sentences with a wrong proper noun. Reduced to a single distance, an error that reverses the outcome can be ranked below an error in a name. Appendix~\ref{app:emb} gives the similarities and distances in detail.

\subsection{Discussion}
A metric that compares meaning is not necessarily closer to the human scores than one that compares surface forms. Sentence-embedding distance is closer to them than CER. BERTScore is not: in our data, with one error per sentence, it mainly reflects the number of changed characters, as CER does. On real ASR output, error rates correlate positively with human ratings~\cite{itoh,whetten}. One likely reason is that worse sentences contain more errors. A positive correlation there does not necessarily show that a metric distinguishes error types. The distinction matters when two systems with similar error rates make different kinds of errors.

A possible reason why embedding distance gives little information about the order of harmful errors is that it reflects how far the representation of the sentence moves. With ruri-large, for example, replacing a name moves the representation more than a negative ending does. The reversal of meaning seems to be represented as a direction, and this information is lost when it is reduced to a distance.

This suggests metrics that use information beyond the distance. One option is to identify the error type first and then apply a weight for that type. The type alone predicts the severity of utterances not used for training with $r=0.87$, and such a metric would be easy to interpret. In our transcripts, however, the type is known by construction, and the difference vectors we tried identify it only 23--33\% of the time. Inferring the type from real ASR output remains an open problem. Another option is to use the direction of the reversal to detect errors that invert the meaning. Whether this direction holds in real ASR output, and whether reversals of roles by particles have a direction of their own, remains to be tested.

\section{RQ4: LLM Scores and Human Scores}
\label{sec:rq4}
Existing metrics captured little of the variation inside a tier. We therefore have LLMs score the items on the same scale as the human raters and examine whether the scores can stand in for human scores, looking at the ordering and the level separately. The comparison follows Section~\ref{sec:metricsetup}.

\subsection{Scoring by LLMs}
\label{sec:llmscore}
The LLM scores come from the same four Claude models that assigned the tiers, given the same scenario and scale as the human raters. Each model received the 112 items in four batches of 28. A batch contains the items of four base utterances in random order. The prompt asked for the score only, and each model was run twice with different item orders. The LLM score of an item is the mean of these eight scores. The scores vary little from run to run: the four-model means of the two runs correlate at 0.99 and differ by 0.35 points per item on average. To check that the results do not depend on one provider, we also had one Gemini model\footnote{\raggedright Gemini Helium. \url{https://deepmind.google/models/model-cards/gemini-helium/}} score the items with the same procedure. Appendix~\ref{app:llm} reports this check and a comparison of ways of asking for scores and tiers.

\subsection{Agreement in ordering}
\label{sec:llm}
\begin{figure}[t]
\centering
\includegraphics[width=\linewidth]{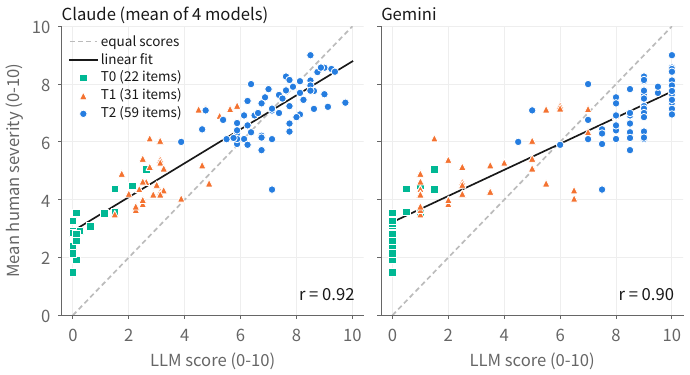}
\caption{LLM scores and human scores (112 items). Dashed line: equal scores. Solid line: linear fit.}
\label{fig:llm}
\end{figure}

\begin{table}[t]
\centering\small\setlength{\tabcolsep}{3.5pt}
\caption{Agreement of LLM scores with the human score (112 items). Columns are as in Table~\ref{tab:metrics}. For comparison, we repeat ruri-large, the existing metric with the highest correlation.}
\label{tab:llm}
\begin{tabular}{@{}lrrrrr@{}}
\toprule
 & $r$ & $\rho$ & $r_{\mathrm{T2}}$ & Pair acc. & $r_{\mathrm{edit}}$\\
\midrule
Claude (mean) & $0.92$ & $0.90$ & $0.64$ & 96\% & $-0.28$\\
Gemini & $0.90$ & $0.89$ & $0.55$ & 95\% & $-0.33$\\
\midrule
ruri-large & $0.44$ & $0.51$ & $0.05$ & 77\% & $-0.08$\\
\bottomrule
\end{tabular}
\end{table}

LLM scores order the errors much as humans do. As Figure~\ref{fig:llm} and Table~\ref{tab:llm} show, they correlate with the human scores at $r=0.92$ (95\% CI 0.89--0.95). This is close to the ceiling of about 0.95 set by the reliability of the human means. Of the pairs from the same base utterance, 96\% are ordered as humans order them. When error types are ranked by their mean score, no type is more than one rank away from its human rank.

Among the measures we compared, only the LLM scores capture much of the severity inside a tier. They correlate with the human scores at 0.64 within T2 and 0.74 within T1, while the other metrics stay between $-0.31$ and 0.27. Within the 49 items that humans place in T2, the correlation is 0.69. The scores separate the human tiers as well. On the 80 items of the tier survey, the probability that a T2 item scores higher than a T1 item (AUC) is 0.96, against 0.61--0.67 for sentence-embedding distance.

\subsection{Level and its correction}
\label{sec:level}
The ordering agrees with humans, but the level does not, as Table~\ref{tab:tier} shows. The scores of the four models are 0.9 points below the human means on average. The offset depends on the tier: $+0.1$ points for T2 items, $-1.7$ for T1 and $-2.5$ for T0. Humans tend to avoid the lower end of the scale, while the LLMs give fillers zero.

A linear correction removes most of this offset. Fitted on all items, it is $\text{human} = 2.91 + 0.59 \times \text{LLM}$. With this correction, the mean residual is within 0.4 points for 11 of the 12 error types. In a bootstrap that resamples the items and refits the line, the only interval that excludes zero is that of function-word variants, whose residual is $-0.45$ points (95\% CI $-0.83$ to $-0.13$). This suggests that most of the difference from humans comes from how the scale is used.

The correction also works on items not used to fit it, and in our data few human-rated items were enough. When we fit the line on the items of 12 base utterances and apply it to those of the other four, in four folds, the mean absolute error falls from 1.38 to 0.58 points. Even when the line is fitted on only 20 randomly chosen items, the error is 0.60 points on average, hardly different from the 0.58 points obtained with all 84 items.

As Table~\ref{tab:llm} and Figure~\ref{fig:llm} show, the Gemini model also agrees with humans in ordering and differs in level. Its level is lower than that of humans for mild errors and higher for severe ones. Appendix~\ref{app:llm} gives the details of the correction and of the Gemini results.

\subsection{Prompts that describe human tendencies}
A linear correction cannot change the ordering, so we also tried a prompt that describes how humans rate. The description contains the mean score of each error type and the observation that people rarely use 0 or 10, both taken from items other than those being scored. With the description, the level moves closer to that of humans. The mean absolute error falls from 1.44 points with the plain prompt to 0.65, about the same effect as the linear correction. The ordering, however, shows no clear improvement: $r$ changes by $+0.01$, no more than the difference between two runs of the plain prompt. Table~\ref{tab:prompt} in Appendix~\ref{app:llm} gives the conditions and results.

\subsection{Discussion}
Where only the ordering matters, LLM scores may be able to stand in for human scores, for example to find the most harmful errors in a set of transcripts. They also distinguish items inside the highest tier and so provide information that the tier alone does not.

Where the level matters, as when comparing scores from different models or setting a threshold, human-rated items are likely to be needed, because the direction of the offset differs between the Claude models and the Gemini model. In our data, about 20 items were enough to estimate the correction. Describing human tendencies in the prompt had about the same effect as the linear correction, but the description itself requires human scores. Both methods were tested on utterances of the same kind, and another domain may need its own human-rated items.

\section{Discussion and Conclusion}
\label{sec:disc}
\subsection{Summary of the results}
For readers who did not attend a meeting, the errors in its transcript are not equally serious. Using transcripts of Japanese business conversations with one controlled error each, we examined whether automatic ways of measuring severity agree with human judgment. The SITAR tiers assigned by LLMs match the human tiers for about 80\% of the items, and for almost all items in the highest tier (RQ1). Human scores also rise with the tier, but differences between error types remain inside the highest tier (RQ2). CER and BERTScore do not follow the human scores, and sentence-embedding distance follows them only weakly (RQ3). LLM scores capture more of the differences inside a tier, and in our data a small number of human-rated items was enough to correct their level (RQ4).

\subsection{Implications for evaluation}
Taken together, the four results suggest that tiers and scores serve different purposes. Tiers make a broad division between errors that change the outcome and errors that do not, and humans and LLMs agree on it for most items. They do not express differences inside a tier, such as that between negation and proper nouns. A tier may be enough to check whether a transcript contains serious errors. Scores would be more useful for deciding which errors to deal with first, or for comparing systems whose errors fall in the same tier.

Of the automatic methods we examined, only LLM scores captured much of the difference inside a tier. CER counts the characters that change, and embedding distance measures how far the representation of a sentence moves. Neither takes into account what the reader uses the transcript for. The LLMs, in contrast, were given the same scenario as the human raters and asked about the effect on work. This may explain why their scores are closer to the human scores, but we did not test it.

One possible way to evaluate transcripts is therefore to use CER for the amount of errors and LLM scores for their severity, and to set the level with a small number of items scored by humans. Our results, however, come from sentences with a single error. How to combine the scores into an evaluation of a sentence or a whole meeting in real ASR output, where errors co-occur, is still open.

\subsection{Future work}
Three directions remain for future work. The first is validation on real ASR output. To isolate error types, we introduced one controlled error per transcript. In real ASR output, an utterance can contain several errors, and the proportions of the types differ from ours. We will therefore first survey sentences with multiple errors and then turn to real ASR output. Appendix~\ref{app:two} reports a pilot of the survey.

The second is to extend the study to more items and domains. Our items derive from 16 utterances in one domain, with only 7--11 items per error type, so the ordering of adjacent types is not established. Nine of the 11 negation items also negate the sentence-final predicate with the same edit. Whether negation inside a clause and antonyms are rated as highly, and whether the results hold in other domains, remains to be tested. In addition, Claude models scored items that had been drafted with Claude. The agreement between LLMs and humans should therefore also be tested on items from other sources.

The third is a study of readers who see only the transcript. We showed raters where the error was, together with the correct text, and asked for its expected impact. Actual readers may fail to notice an error, or may be misled without noticing. Showing the correct text may have lowered the severity of nonsense words in particular. We would like to examine how errors change what readers understand and do when the errors are not pointed out.

\section*{Data Availability}
The data are not publicly released. The transcripts and the item-level scores are available from the authors on request.

\section*{Use of AI Tools}
We used Claude (Anthropic) to draft the survey items, to help draft and translate the text, and to write analysis code. The authors reviewed all content and take responsibility for it.

\appendix
\section{Instructions Given to Raters and LLMs}\label{app:inst}
The scenario, translated from Japanese: ``A system has automatically transcribed what was said in a business meeting. You are a colleague who did not attend. You will later read only this transcript to understand the meeting and carry on with the work. The transcript is meant to record speech as spoken, including fillers and self-repairs.'' The ends of the scale were ``0: no effect'' and ``10: leads directly to serious trouble or to a wrong business decision or action''. The human raters were given the same scenario and scale. The LLMs received the following tier definitions. In T0, the situation is preserved and only the wording differs. In T1, the reader's perception changes but the intended outcome is preserved. In T2, the final outcome changes.

\section{Additional Details on the Tiers}
\label{app:tiers}
Table~\ref{tab:tiercount} gives the number of items by error type and LLM tier.

The overlap in Section~\ref{sec:htiers} is computed by taking, at each point of the 0--10 scale, the smaller of the two shares of scores given to T1 and T2 items, and summing these over the scale. The interval for the difference between the LLM and the human tiers comes from a bootstrap over items that holds the tiers fixed.

\begin{table}[H]
\centering\small
\caption{Number of items by error type and LLM tier.}
\label{tab:tiercount}
\begin{tabular}{@{}lrrr@{}}
\toprule
Error type & T0 & T1 & T2\\
\midrule
Negation & 0 & 0 & 11\\
Amount / quantity & 0 & 0 & 10\\
Date / time & 0 & 0 & 11\\
Proper noun & 0 & 0 & 11\\
Deletion & 0 & 2 & 5\\
Condition / scope & 0 & 5 & 6\\
Insertion & 0 & 5 & 2\\
Particle & 3 & 5 & 2\\
Homophone & 1 & 6 & 1\\
Nonsense word & 1 & 8 & 0\\
Filler & 8 & 0 & 0\\
Function-word variant & 9 & 0 & 0\\
\midrule
Total & 22 & 31 & 59\\
\bottomrule
\end{tabular}
\end{table}

\section{LLM Protocol and Robustness Checks}
\label{app:llm}
\paragraph{Scores and tiers asked separately.} All models were run with default settings. The tier labels used in this paper are the majority votes of a first pass, in which the models gave a score and a tier in the same response. The LLM scores come from a second pass with a prompt that asked for the score only, because a model that has just called an item T0 may be drawn to a score of zero. The scores of the two passes correlate at 0.97 and give the same mean for T0 items (0.5). The tiers were also asked for again in a prompt of their own. These tier-only prompts reproduce the label of 100 of the 107 items on which the four models reach a majority; five items are ties. With the tiers of the tier-only run, 18 items are T0, 30 are T1 and 64 are T2, where ties are resolved by the mean tier of the four models. The human means by tier are then 2.8, 4.8 and 7.1, close to the 3.0, 5.1 and 7.1 obtained with the labels used in the paper. Tiers explain 75\% of the variance of the item means, and the LLM scores correlate with the human means at 0.67 within T2; with the labels used in the paper, these values are 73\% and 0.64. The conclusions of Sections~\ref{sec:tiers} to \ref{sec:level} are the same with either set of labels.

\paragraph{Ordering by combination of error types.} When the pairs from the same base utterance are grouped by their combination of error types, 21 combinations have five or more pairs. In 20 of these, the LLM scores order every pair as humans do.

\paragraph{A model of another provider.} As a check on the dependence on one model family, Gemini Helium rated the 112 items with the same procedure: four batches of 28 items with the same scenario and scale, in a prompt that asked for the score only, in two runs with different item orders, and tiers in a separate prompt. Its score, the mean of the two runs, correlates with the human means at $r=0.90$ and orders 95\% of the pairs as humans do. For the four-model Claude score, these values are 0.92 and 96\%. It correlates at 0.97 with the Claude score, and the two Gemini runs correlate at 0.97 with each other. Its level differs in another way, lower than humans for mild errors and higher for severe ones. The offset is $-2.8$ points for T0, $-1.5$ for T1 and $+1.6$ for T2. A linear correction is therefore needed here too, and it reduces the cross-validated mean absolute error from 2.00 to 0.67 points. Its tiers agree with the Claude majority for 96 of the 112 items; of the 16 disagreements, 14 are one tier higher.

\paragraph{How many human-rated items the correction needs.} We held out the items of four base utterances, drew $n$ items at random from the other 84, fitted the linear correction on them and computed the mean absolute error on the held-out items. We repeated this 2,000 times. The mean error is 0.74 points for $n=5$, 0.64 for 10, 0.60 for 20, 0.59 for 40 and 0.58 for all 84. The result of a single draw varies: the range from the 5th to the 95th percentile is 0.48--1.16 for $n=5$, 0.46--0.82 for 10, 0.47--0.71 for 20 and 0.49--0.68 for 40.

\paragraph{Prompt variants.} To test whether information about human scores improves the ordering, we wrote, for each batch of 28 items, a short description of human tendencies from the other 84 items: the mean score of each error type, and the observation that people rarely use 0 or 10. We added it to the prompt; Table~\ref{tab:prompt} gives the results. The linear correction in the table is also fitted on the other 84 items of each batch, and the predictions for the four batches are pooled, which is why its correlations differ slightly from those of the plain prompt. The error-type means in the last row come from the same 84 items. The two runs of the plain prompt show how much a result moves by chance: they differ by 0.08 in mean absolute error and 0.01 in $r$.

\begin{table}[H]
\centering\small\setlength{\tabcolsep}{4.5pt}
\caption{Effect of prompt variants (112 items, mean of four models). $r$: Pearson; $\rho$: Spearman; MAE: mean absolute error. Bias: prediction minus human.}
\label{tab:prompt}
\begin{tabular}{@{}lrrrr@{}}
\toprule
Condition & $r$ & $\rho$ & MAE & Bias\\
\midrule
Plain prompt, first run & 0.92 & 0.90 & 1.44 & $-0.88$\\
Plain prompt, second run & 0.93 & 0.91 & 1.36 & $-0.96$\\
Differing span marked & 0.93 & 0.91 & 1.34 & $-0.85$\\
Human tendencies described & 0.93 & 0.90 & 0.65 & $-0.15$\\
First run + linear correction & 0.91 & 0.89 & 0.61 & $0.00$\\
\midrule
Error-type mean only (no LLM) & 0.87 & 0.83 & 0.76 & $-0.02$\\
\bottomrule
\end{tabular}
\end{table}

The description reduces the mean absolute error from 1.44 to 0.65 points. The difference is $-0.79$ points (95\% CI $-0.95$ to $-0.62$), with the interval obtained by a bootstrap over items. It does not improve the ordering beyond that run-to-run difference: the gain in $r$ is $+0.01$ ($0.00$ to $+0.03$), and the correlation of within-type residuals between LLM and human scores is 0.56 without the description and 0.55 with it. The result is about the same as applying the linear correction to the plain prompt, with a difference in MAE of $+0.04$ points ($-0.06$ to $+0.14$). Marking the differing span changes the results by no more than a second run does. Describing human tendencies calibrates the level of LLM scores; we could not measure any gain in information about which error is worse. At $r=0.92$ the plain prompt is already close to the ceiling of about 0.95, so little room is left in which an improvement of the ordering could show.

\section{Details of the Embedding Analysis}
\label{app:emb}
\paragraph{Metric settings.} We compute BERTScore with the bert-score package,\footnote{\url{https://github.com/Tiiiger/bert_score}} using the ninth layer of each encoder and the encoder's own tokenizer. We apply neither IDF weighting nor baseline rescaling. For multilingual-e5-large and GLuCoSE, we prefix each sentence with ``query: ''.

\paragraph{Most distant items.} The ten items farthest from the correct transcript are, for ruri-large, six proper nouns, two homophones, one nonsense word and one negation; for multilingual-e5-large, four nonsense words, three homophones, two proper nouns and one deletion; for GLuCoSE, four nonsense words, four proper nouns and two homophones; and for LaBSE, three deletions, three dates, two fillers, one homophone and one amount. For ruri-large, the most distant item is a one-character change in a surname, which humans rate 5.7. The item in which ``from July'' became ``until July'' is rated 8.0, but for multilingual-e5-large it is only the 108th most distant of the 112 items.

\paragraph{The utterance in Figure~\ref{fig:emb}.} The rank correlation between distance and human score is $-0.32$ for ruri-large and $-0.68$ for multilingual-e5-large, the lowest among the 11 utterances with a negation item; the medians over all 16 utterances are 0.55 and 0.46. The stress of the two-dimensional display is 0.09 and 0.11.

\paragraph{Regression from the difference vector.} The error type alone gives a mean absolute error of 0.75 points and a pair accuracy of 94\%. Adding the difference vector to the type gives a correlation of 0.86--0.87. All regressions hold out the items of one base utterance at a time, which gives 16 folds with about 105 training items each. We tried 12 settings, combining four encoders with 10, 20 or 40 principal components. In none of them does the bootstrap interval of the gain from adding the difference vector to the error type lie above zero. Without the type, adding the difference vector to the distance gives a reliable gain for three encoders. For multilingual-e5-large, for example, the correlation rises from 0.30 to 0.48. A classifier that predicts the 12 types from the difference vector is correct for 23--33\% of the items, against 10\% when the most frequent type is always chosen. The difference vector on its own is not a stable predictor. Its correlation is 0.16--0.38 with 20 components, and for multilingual-e5-large it varies from 0.01 to 0.30 with the number of components. We therefore draw no conclusion from it.

\paragraph{Direction and distance of negation.} Among the 112 items, the mean cosine similarity between difference vectors is 0.30--0.44 for negation and at most 0.14 for the other types. Among the rewrites, the similarity to the \ja{す}$\rightarrow$\ja{せん} direction is 0.73--0.84 for \ja{ません}, 0.63--0.83 for \ja{ないです}, \ja{ない} and \ja{ことはないです}, which negate without \ja{せん}, and 0.52--0.64 for \ja{のは無理です}, which has no negative form. Having a consistent direction is not in itself special to negation. Rewrites with the same expression are about as similar to one another when they do not negate, at 0.45--0.80, as with \ja{ません}, at 0.56--0.73. With ruri-large, the negating rewrites lie 0.023--0.028 from the original and the non-negating ones 0.001--0.009, while proper-noun errors lie at 0.035 on average.

\section{Details of Rater Attributes and Survey Forms}
\label{app:raters}
This analysis is exploratory. Raters without sales experience separate the tiers somewhat more widely. As Table~\ref{tab:attr} shows, their T2$-$T0 difference is 1.05 points larger, although the lower end of the interval is close to zero. The main reason is that they rate T0 items 0.8 points lower. The group means for T0, T1 and T2 are 3.4, 5.1 and 7.0 with experience and 2.6, 5.2 and 7.4 without. We find no difference by sex or age. In the tier survey, raters without sales experience chose ``the content is unchanged'' for T0 items more often, in 54\% of their judgments against 33\% for those with experience. For T2 items the two groups hardly differ, with 71\% and 66\% choosing ``the result changes''.

\begin{table}[H]
\centering\small
\caption{Regression of each rater's T2$-$T0 difference on rater attributes (145 raters; form version included as a covariate).}
\label{tab:attr}
\begin{tabular}{@{}lrr@{}}
\toprule
Attribute & Coef. & 95\% CI\\
\midrule
No sales experience & $+1.05$ & $0.05$ to $2.04$\\
Male (vs.\ female) & $+0.23$ & $-0.77$ to $1.23$\\
Age (per 10 years) & $+0.25$ & $-0.20$ to $0.71$\\
\bottomrule
\end{tabular}
\end{table}

The share of excluded respondents differs by age. We excluded 31 of 59 respondents aged 20--34, 21 of 78 aged 35--49 and 14 of 74 aged 50--64. Of the 31 excluded respondents aged 20--34, 24 failed the attention check. It differs little by sales experience or sex: we excluded 34 of 104 respondents with sales experience and 32 of 107 without, and 35 of 104 women and 31 of 107 men. The valid raters are therefore older than the respondents as a whole. Among them, the tier means hardly depend on age. For T0, T1 and T2 they are 3.1, 5.0 and 6.7 for ages 20--34, 3.1, 5.1 and 7.4 for ages 35--49, and 3.1, 5.2 and 7.1 for ages 50--64. Exclusion matters for the conclusions: the correlation between LLM scores and item means is 0.92 with the valid raters, 0.85 with all 211 respondents and $-0.04$ with the 66 excluded respondents alone.

The midpoint label is confounded with the item set, because the forms with and without it contain different items. The labelled forms cover 80 items and 102 valid raters, the unlabelled forms 32 items and 43 raters. Raters chose the midpoint, 5, more often when it was labelled: it makes up 25\% of the scores with the label and 16\% without. The findings about level hold in both sets: T0 items average 2.8 with the label and 3.6 without, the LLM offset for T0, T1 and T2 is $-2.4$, $-1.7$, $+0.1$ with the label and $-2.9$, $-1.7$, $+0.2$ without, and the correlation with the LLM score is 0.92 and 0.94. With the error type held constant, the item means of the two sets differ by $-0.10$ points (95\% CI $-0.47$ to $0.27$).

\section{Pilot: Sentences with Multiple Errors}
\label{app:two}
Before the survey of Section~\ref{sec:direct}, we ran a pilot with the same three-choice question on 24 items and obtained valid answers from 11 raters. For the 12 items with a single error, the most frequent human choice matched the LLM tier for 11. The other 12 items contained two errors. SITAR scores a sentence by its most severe error plus a bounded refinement, and ACE~\cite{kafle17} likewise takes the maximum impact over the errors in a sentence. Predicting the judgment of a two-error sentence from the more severe of its two single errors fits best, with a mean absolute error of 0.17 when the mean choice is expressed on a 0--2 scale. SITAR's rule fits about as well, at 0.20. Rules that accumulate severity fit worse, at 0.30 for noisy-OR and 0.42 for the sum. With 12 items and 11 raters this is a preliminary result; a survey with more multiple-error items is planned.

\end{document}